\documentclass[10pt,twocolumn,letterpaper]{article}

\usepackage[pagenumbers]{cvpr} 

\usepackage[most]{tcolorbox}
\usepackage{alltt}
\usepackage[table]{xcolor}

\usepackage{algorithm}
\usepackage[noend]{algpseudocode} 
\newcommand{\Sv}{\mathcal{S}_{\mathrm{v}}}   
\newcommand{\Si}{\mathcal{S}_{\mathrm{i}}}   
\newcommand{\bbox}{\mathrm{bbox}}
\newcommand{\cossim}{\mathrm{cos}}
\algrenewcommand\algorithmicrequire{\textbf{Input:}}
\algrenewcommand\algorithmicensure{\textbf{Output:}}
\algnewcommand{\LineComment}[1]{\State \(\triangleright\) #1}

\usepackage{microtype}

\renewcommand{\paragraph}[1]{\vspace{.5em}\noindent\textbf{#1.}}

\definecolor{cvprblue}{rgb}{0.21,0.49,0.74}
\usepackage[pagebackref,breaklinks,colorlinks,allcolors=cvprblue]{hyperref}
\usepackage{caption}
\usepackage{booktabs,graphicx,makecell}
\def\confName{CVPR}
\def\confYear{2027}

\title{Tracking-by-text: Supplementing Appearance-based Object Trackers with Textual Memory}

\author{Aarush Umap \quad Bharath Hariharan\\
Cornell University
}

\begin{document}

\twocolumn[{%
\renewcommand\twocolumn[1][]{#1}%
\maketitle
\begin{center}
    \centering
    \captionsetup{type=figure}
    \includegraphics[width=\textwidth]{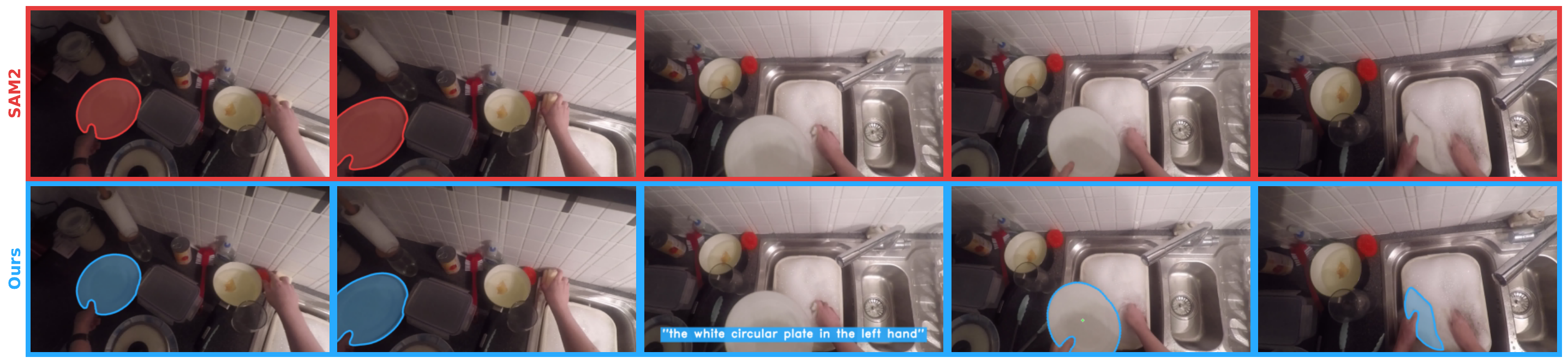}
    \captionof{figure}{Top row: SAM2 fails to recover object track after camera motion seen in the middle column. Bottom row: Our pipeline, Tracking-by-text, correctly identifies the lost object with textual memory and continues tracking. Sequence from TREK-150 \cite{dunnhofer_is_2021}.}
    \label{fig:teaser}
\end{center}%
}]

\begin{abstract}
Tracking objects in egocentric video provides rich information for downstream tasks like studying human behavior and training autonomous agents, however, the setting proves difficult for current appearance-based trackers. Existing methods focus on maintaining rich, high-dimensional short term memory to track appearance and spatial continuity. As such these methods underperform when scenes rapidly change in the face of sudden camera motion, motion blur, or occlusion. In this paper, we introduce a simple pipeline for object tracking that builds cheap, long-term memory by way of language that we name Tracking-by-text. By supplementing the appearance signals from base trackers with textual memory, we improve the ability to recover object tracks lost in complex egocentric scenes. Our pipeline is training-free, building on base trackers and acting only when they lose track. We show that this joint tracking improves performance by nearly 7 points in tracking success. Additional results can be found at \url{https://trackingbytext.github.io/}.
\end{abstract}    
\begin{figure*}[ht]
    \centering
    \includegraphics[width=\textwidth]{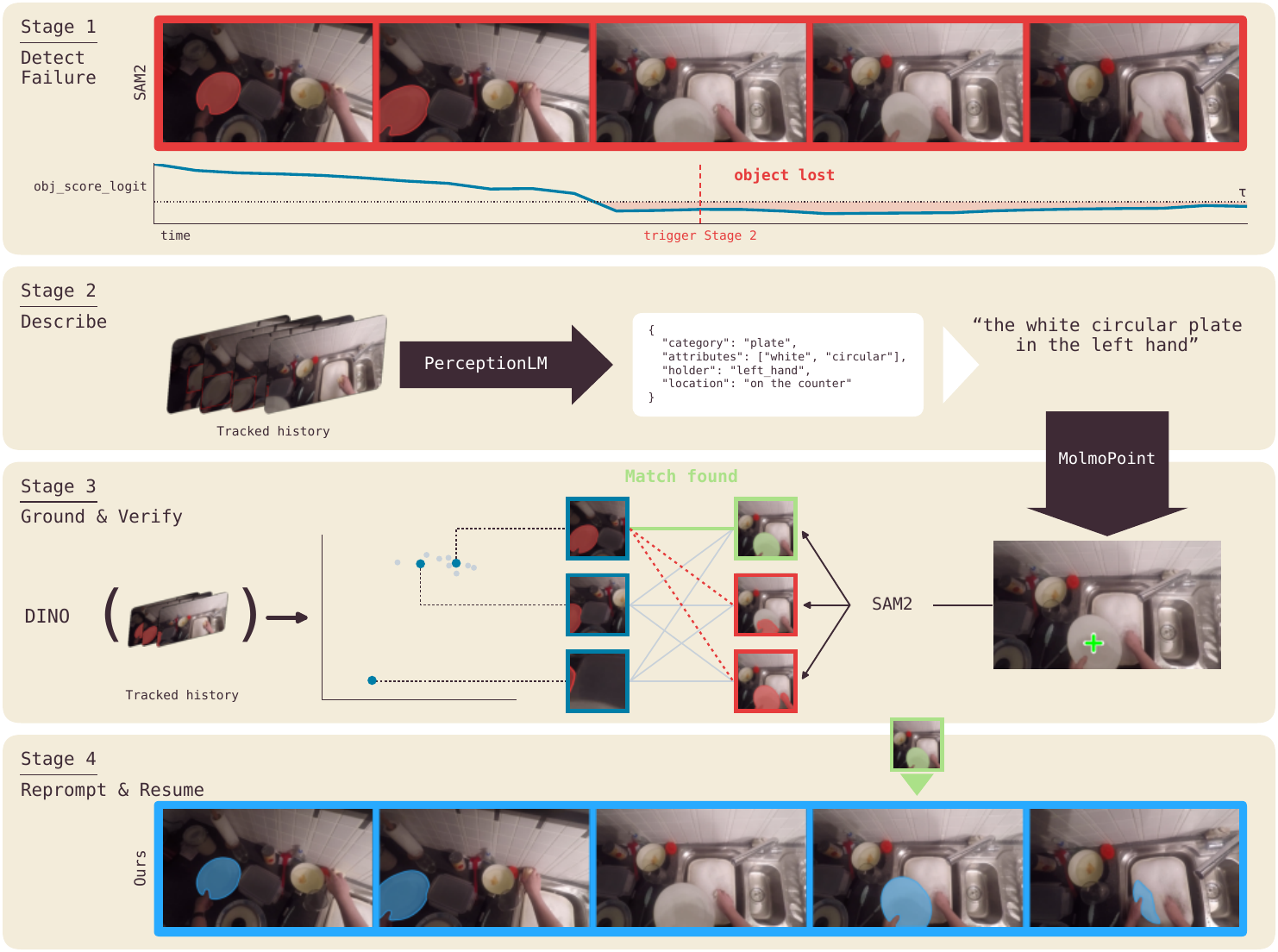}
    \caption{A summary of the Tracking-by-text pipeline.}
    \label{fig:pipeline}
\end{figure*}

\section{Introduction}
\label{sec:introduction}
Consider \Cref{fig:teaser}, where a person grabs a plate with their left hand, grabs a sponge with their right, and proceeds to wash the plate. It is a simple, every-day interaction, but state-of-the-art object trackers like SAM2 \cite{ravi_sam_2024} flounder: when the egocentric camera moves suddenly from the dishes to the sink, SAM2 loses track. The reason is that there are now too many round white things in the field of view. Which round white item is it supposed to track?

Tracking failures like this are ubiquitous.
Trackers fail when the camera moves too quickly, objects move out of view, when they are occluded by other objects, or when they are surrounded by distractors of similar appearance.
The reason for these failures is that existing trackers seem to rely primarily on appearance and 2D spatiotemporal continuity: they expect objects to maintain their appearance and to move slowly through the visual field.
When the camera moves suddenly, or the object is occluded or is out of frame, the spatiotemporal cue is lost.
When the object re-enters the frame but is surrounded by other objects of similar appearance, trackers struggle to re-identify the object.

These failures are particularly exacerbated in egocentric videos for a multitude of reasons. 
First, people move their head frequently to focus on the next task they need to do, causing significant, rapid camera motion.
Second, people often move objects around, causing objects to disappear from view, and reappear later.
As such, trackers struggle significantly more in egocentric videos~\cite{dunnhofer_is_2021, dunnhofer_is_2025}.

How can we mitigate these failures? We posit that higher-level reasoning beyond appearance and spatial position is necessary. For instance, in \Cref{fig:teaser}, we can see that the plate in question is being held by the person's hand, which means that likely the person is carrying the plate.
Therefore, when the camera moves suddenly and we lose track of the plate amidst a sea of similar round white objects, we can simply search for the round white plate \emph{held by the person's hand} and -- voila! -- easily disambiguate to find the right object.

In this paper we formalize this insight into an object tracking pipeline that specifically targets failures of modern state-of-the-art trackers such as SAM2.
Our pipeline (a) detects when the base SAM2 tracker fails, (b) calls a vision language model to describe the \emph{object's state} just before it disappeared, and (c) uses a grounding model to recover the object from this state description when it reappears.
Thus, our system maintains a \emph{textual memory} of object state just before disappearance, and uses this textual memory to recover when the object re-emerges.
Our approach, which we christen Tracking-by-text, is training-free and is designed so that it only kicks in when the base tracker fails, thus providing a strict improvement over prior art.

We evaluate our approach on the challenging egocentric tracking domain, where tracking failures are frequent. 
We find that our approach provides nearly a 7 point improvement in tracking success on difficult sequences from EgoTracks \cite{tang_egotracks_2023} a 4.2 point improvement on sequences with object disappearances in the TREK-150 benchmark\cite{dunnhofer_is_2021}.



\begin{figure*}[t]
  \centering
  \includegraphics[width=\textwidth]{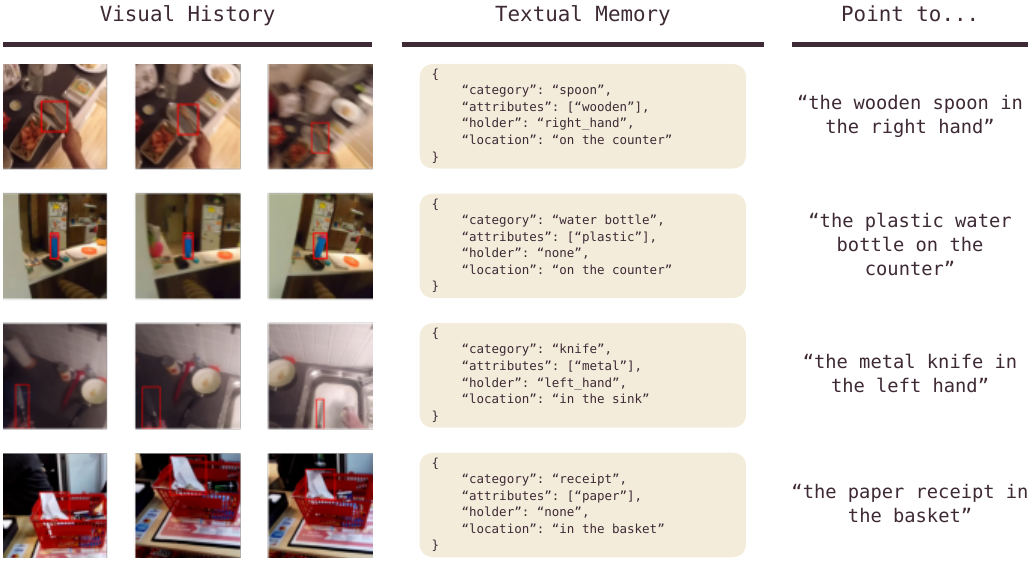}
  \caption{Qualitative examples of JSON responses generated by PerceptionLM\cite{cho_perceptionlm_2025}. The right most column shows the compiled phrase that MolmoPoint\cite{clark_molmopoint_2026} then receives.}
  \label{fig:textual_memory}
\end{figure*}
\section{Related Works}
\label{sec:related_works}

\subsection{Tracking Paradigms}

Early learning-based methods for object tracking frame the problem definition as a classification and estimation task \cite{danelljan_atom_2019, bhat_learning_2019}. Although these methods factor in both the object of interest and its surrounding, they require expensive updates and suffer from noise introduced at any point \cite{dai_high-performance_2020}. The task of single object tracking has since experienced 3 main shifts in paradigms that improve upon its predecessors to better remember an object’s appearance and location.

\paragraph{Tracking-by-detection} Following the success of deep object detection models \cite{resnet_he_2015}, tracking models adopted deeper architecture to isolate visual feature embeddings of template objects and compare detections of similar objects in subsequent frames. Siamese networks are a popularly leveraged architecture to directly facilitate the comparison of object features but face challenges with visually similar distractor objects and continually changing target object appearances \cite{bertinetto_fully-convolutional_2021, voigtlaender_siam_2020, zhang_learning_2019}.

\paragraph{Tracking-by-attention} While tracking-by-detection focuses on a single frame's search regions and their relation to a single template, tracking-by-attention utilizes the global nature of transformers to look beyond local neighborhoods of information and factor in temporal information without the need of explicit heuristics \cite{meinhardt_trackformer_2022}. Transformer based models largely out-compete the tracking-by-detection but underperform when object absences get longer \cite{meinhardt_trackformer_2022, yan_learning_2021, cui_mixformer_2022, ye_joint_2022, tang_egotracks_2023}.

\paragraph{Tracking with explicit memory} 
Recent methods explicitly leverage dedicated memory systems to address common issues like object disappearances and reappearances, appearance changes, occlusions, and distractions \cite{avidan_xmem_2022, ravi_sam_2024, cheng_putting_2024}. The memory-based paradigm extrapolates transformers' spatio-temporal reasoning to act on persistent representations of frames and masks. To this end, XMem introduces a hierarchical multi-store memory which Cutie complementes with learned object queries. SAM2 combines and refines these concepts with large scale training, quickly cementing itself as a competitive solution to object tracking. Follow ups of SAM2 like SAMURAI \cite{yang_samurai_2024} and DAM4SAM \cite{videnovic_distractor-aware_2024} improve results on long video by adjusting memory mechanisms and training data.\newline

\noindent Each of the discussed paradigms relies on visual characteristics and their similarity to assign tracks, failing in the difficult first person vision setting where visual continuity is not guaranteed. Our approach differs in that we extend the reasoning beyond pure appearance-based matching to add explicit textual memory that better informs the tracking process.

\subsection{Grounding with MLLMs}
As multi-modal research advances visual and language processing, frontier models seek to marry the two modalities by enabling grounded reasoning \cite{rasheed_glamm_2024, lai_lisa_2024, bai_qwen25-vl_2025}. Building on the transformative work CLIP \cite{clip_radford_2021}, modern methods use the shared embedding space to accomplish tasks from captioning \cite{rasheed_glamm_2024}  to localization \cite{liu2024groundingdinomarryingdino, bai_qwen25-vl_2025, clark_molmopoint_2026}. Recently, attention has shifted towards improving understanding in videos \cite{zhu2025internvl3exploringadvancedtraining, cho_perceptionlm_2025, bai_qwen25-vl_2025}. Our approach leans on both directions, namely with video captioning and grounding to build a representative textual memory.

\begin{figure*}[ht]
    \centering
    \includegraphics{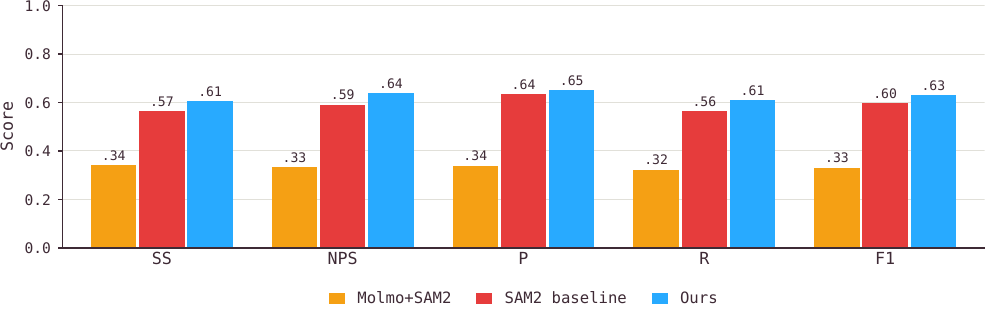}
    \caption{Comparison between Tracking-by-text (Ours), SAM2, and the naive baseline Molmo+SAM2 on the 38 TREK-150 sequences with at least one object absence. In such cases, our pipeline outperforms both SAM2 and the naive baseline across all metrics.}
    \label{fig:trek_absent}
\end{figure*}
\subsection{Egocentric Tracking}
Recently, there has been a growing interest in recovering the performance lost due to the challenging nature of egocentric video. As majority of prior datasets and benchmark are all centered around third person video \cite{huang_got-10k_2021, fan_lasot_2020}, the community has banded together to gather and annotate sizable egocentric data with works like Epic-Kitchens and Ego4D \cite{damen_scaling_2018, damen_rescaling_2020, grauman_ego-exo4d_2023}. Subsets of these works extend challenges to include object tracking \cite{tang_egotracks_2023, darkhalil2022epickitchensvisorbenchmarkvideo}. 

In the egocentric setting, generic object trackers show a decline in performance which has inspired methods like EgoSTARK \cite{tang_egotracks_2023} to adjust training data such that the domain gap is reduced. However, fine-tuning methods suffer from lack of generality. Our method is training-free and build on the otherwise strong performance of large scale trackers like SAM2.

Tracking in egocentric can be extended to 3D where the goal is no longer to simply find the object per frame but rather to know the precise 3D coordinates of the object at all times. OSNOM \cite{plizzari_spatial_2024} formalizes the 3D tracking wherein the task requires tracking world-coordinate locations of a target object even when it is out of sight. Lift, Match, Keep \cite{plizzari_spatial_2024} and Whareformer \cite{chalk_whareformer_2026} use known camera poses and object features to associate objects with existing tracks leaving the method vulnerable in scenes where 3D geometry and camera information is completely unknown. LEDGER \cite{chaudhari2026lookbackunderstandingpersistence} builds a memory of objects in an egocentric scene that can be queried for spatio-temporal localization, and although not explicitly a tracking system, can help relocate objects. However, this system underperforms in cases of high frequency hand-object interactions and inherits the 3D geometry concerns from aforementioned methods. Tracking-by-text remains in 2D but adopts asking the basic questions: \textit{what} is the object and \textit{where} is it.

\begin{figure*}[ht]
    \centering
    \includegraphics{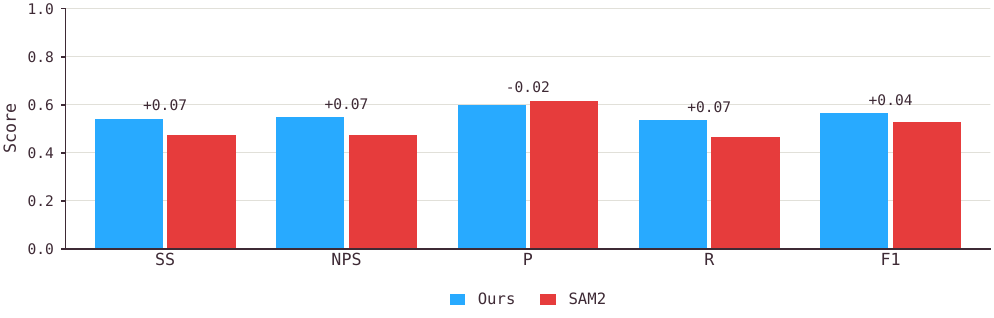}
    \caption{Comparison between Tracking-by-text (Ours) and SAM2 on the \texttt{Ego50} subset of EgoTracks. Marked above each pair are the deltas measured where $\Delta$ is the paired difference (Ours - SAM2). On Success Score (SS), Tracking-by-text outperforms SAM2 by {$13.8\%$}.}
    \label{fig:full50_bar_chart}
\end{figure*}

\section{Method}
\label{sec:method}
Object tracking requires reasoning about an object's past and the past's implication for its future. Modern trackers imbue this reasoning through feature representations of tracks and object appearances. However, these methods fail when scenes rapidly change and in \Cref{fig:teaser}, we see exactly one such case: when the camera wearer quickly turns their head to the sink, SAM2 fails to keep track of the plate it was prompted to follow. With Tracking-by-text, we present a solution that recalls an object's last seen state as high-level reasoning to recover a base tracker's lost tracks.

In this section, we explore the components that define our pipeline that adds textual memory for object tracking. Our method improves SAM2 in situations it finds difficult in 4 stages. First, we use SAM2's own internal signals to determine when our pipeline must activate. We then use a vision language model (VLM) to compactly remember the object's trajectory thus far. After, we relocate the object using the additional textual information. Finally, we return back to object tracking with SAM2 with stronger signals. A summary of the pipeline is shown in \Cref{fig:pipeline}.


\subsection{Trigger Signals}

In the egocentric setting, objects often disappear from the scene or get blurred in instances of rapid camera motion causing difficulty in recovering objects for existing trackers. While an object remains in frame, however, trackers excels \cite{dunnhofer_is_2025}. As such, our pipeline exists to recover only from those difficult cases and return a base tracker's stability. To test this effect, we use state-of-the-art tracker, SAM2 \cite{ravi_sam_2024}. To know when our system must be called, we investigate using SAM2's own occlusion score. On top of its mask prediction for each frame, SAM2 emits an occlusion score that has been tuned to predict if the object is present in the scene and a predicted IoU score that aims to measure mask-quality. We elect the occlusion score as it maps best with our intent to find when SAM2 believes the object may be missing. While the score varies largely between predictions and does not serve well as a confidence metric, the sign of the raw logits directly correlates with its decision to emit a mask. To trigger our system, we wait for $ n_{trigger} $ frames where raw logit score $ < 0.0$ signaling that SAM2 believes the object has been missing for at least $ n_{trigger} $ frames. In these cases, SAM2 does not make any predictions.

\subsection{Tracking in Language}
Within our pipeline after experiencing a trigger, we incite reasoning about the object's history by prompting a VLM with annotated frames. The VLM's goal is to concisely convey the object's state from before SAM2 stopped its tracking. To achieve this, we leverage PerceptionLM's \cite{cho_perceptionlm_2025} ability to understand video and its video captioning strength.

Naively asking the model where it thinks the object is leads to unstructured output often misclassifying the object entirely. Instead, we choose to separate the reasoning in two parts: (1) recognizing the object and its attributes and (2) understanding the object's history for localization. To better inform PerceptionLM on these two tasks, we supply frames annotated with SAM2 produced masks represented as bounding boxes. We choose bounding boxes over masks as a non-trivial failure point of mask annotations is conflating properties of the mask with those of the object, most commonly overlay color. Rather than exhaustively providing all frames, we use a max of 20 evenly spaced frames as to avoid using the full budget and receiving degenerate outputs.

To explicitly force the separation of reasoning described above, we request the output to be in JSON structure with the following fields: \texttt{category}, \texttt{attributes}, \texttt{holder}, \texttt{location}. Category is a short 1-3 name of the object. The attributes field asks for a list of 0-2 visible features that help differentiate the object from similar objects. We then split the object's possible location into two fields that identify whether the object is in someone's hands or stationary respectively. We propose using this intentional divide as stationary objects can be described by static locations but hand held objects rapidly move and can be located by first locating the hands. The holder specifically queries \textit{which} hand(s) the object resides in as four possible options, left, right, both, or none. Location is only non-null when holder is none and is prompted to be a short phrase of where the object rests. Qualitative examples are shown in Figure \ref{fig:textual_memory}. We then compile the JSON into a readable phrase which prefers hand state information over static location descriptions. This choice is made as any hand-held object is likely to experience motion and cannot be described by a single location. 
We additionally experiment with providing these motivations directly to the VLM and allowing it to compose the final phrase itself without any explicit JSON structuring. In this configuration, each field is described individually and the VLM is prompted to construct its phrase in the exact manner mentioned in the following step.

\subsection{Re-identifying the Object}

To re-identify the object based on its history and context clues, we assign MolmoPoint the job of finding candidate pixel locations in subsequent frames. We design the phrase produced by the VLM to allow MolmoPoint to properly locate the object in any given frame following the structure "Point to the [attribute] [object category] [location/hand state]". MolmoPoint's coarse-to-fine search lends itself to the phrase format where it can first look towards the static location or hand state as described and then refine its search to the object's specification. 

While MolmoPoint shows impressive ability to locate the described object, we take precautionary steps to avoid trusting false positives. Marrying the language based localization with appearance based matching, we perform a similarity check with historical object appearance that mitigates using incorrect points. First, we use the point as a direct prompt to SAM2 in image mode which returns a set of 3 masks $\{M_1, M_2, M_3\}$ where each mask $M_i$ corresponds to a prediction at a specific scale. These masks are emitted as a point is an ambiguous prompt. We then compute DINOv3 \cite{simeoni_dinov3_2025} mean pooled features for each mask in the tracking history $\{H_1, \dots, H_T\}$. In order to manage a growing history and changing appearances, we find the k-medoid features $\{\hat{H_1}, \dots, \hat{H_k}\}$. Similarly, we mean pool the features of the 3 candidate masks such that we have $\{\hat{M_1}, \hat{M_2}, \hat{M_3}\}$. Once we have collected historical features and candidate features, we compute the max pairwise similarly where indices $i\in \{1,\dots,k\}, j\in \{1,2,3\}$ as 
$$\max_{j}  cosine\_sim(\hat{H_i}, \hat{M_j})$$
\noindent and use the mask associated with $\hat{M_j}$ as the chosen mask. We only accept the mask if the resulting similarity score exceeds some threshold $\tau_{sim}$. This process is illustrated in the third row of \Cref{fig:pipeline}.

\subsection{Reprompting SAM2}
Upon finding $M_{j}$, our pipeline must use SAM2 to continue tracking the object. SAM2 accepts additional prompts to use as corrections, a behavior we take advantage of by prompting at frame j with the bounding box that describes $M_j$. The bounding box allows SAM2 to condition its segmentation of frame j directly on its history providing a second confirmation of mask scale. From there, we loop back to the first step of the pipeline and execute until the end of the frames. If SAM2's original video track has a mask at frame j or earlier, we opt to use SAM2's prediction and allow it continue instead. We make this choice as SAM2 benefits from high quality short term spatiotemporal memory, allowing it to find objects at small scales on recovery. In effect, this acts as a race between SAM2 and the earlier step giving SAM2 to chance to recover on its own.

\section{Experiments}
\label{sec:experiments}

\paragraph{Datasets} We evaluate our pipeline on two egocentric, single object tracking datasets, namely TREK-150\cite{dunnhofer_is_2021} and EgoTracks\cite{tang_egotracks_2023}. 

TREK-150 is built from EPIC-KITCHENS-55 \cite{damen_scaling_2018} and features 150 object tracking sequences with densely annotated bounding boxes. In TREK-150, objects in the dataset disappear an average of 0.6 times per sequence for a mean duration of 0.4s. We compute performance of baselines and our pipeline over the entire benchmark at 10fps using the OPE protocol. 

EgoTracks is a large scale subset of Ego4D \cite{grauman_ego4d_2022} with clearly defined training, validation, and evaluation splits. We reserve the tracks in the validation set for our benchmarking and use a small fraction of training videos for sweeping similarity thresholds. Due to compute constraints, we arbitrarily sample 50 such sequences from unique videos as our test set, which we will refer to as \texttt{Ego50}. EgoTracks evaluates on 4 protocols varying where tracking begins and where the template comes from. These protocols were designed for trackers that take in a cropped image of the target object from the video and use that to initialize the trackers from any start location. To match SAM2's expectations, we introduce a new protocol, Visual Crop Template - Forward (VCT-Forward) wherein the crop's bounding box is the prompt and tracking begins from the frame the crop was annotated at. Under VCT-Forward, objects disappear 12.7 times on average, with a mean duration of 13.8s in \texttt{Ego50}. We compute performance over these two subsets at the annotation rate, 5fps.


\paragraph{Metrics} We primarily measure the Success Score (SS) and Normalized Precision Score (NPS) metrics as used in \cite{dunnhofer_is_2021}. We similarly adopt EgoTracks' \cite{tang_egotracks_2023} metrics for Precision (P), Recall (R), and F1. We exclude both General Success Robustness, as it better fits TREK-150's MSE protocol, and sweeps over multiple confidence thresholds for EgoTracks style metrics as there exists no such analog for SAM2.

\paragraph{Implementation Details} Our pipeline employs SAM2 \cite{ravi_sam_2024} as the base tracker, MolmoPoint-8B \cite{clark_molmopoint_2026} as the grounding model, DINOv3 \cite{simeoni_dinov3_2025}, and PerceptionLM-8B \cite{cho_perceptionlm_2025}. For EgoTracks, we run MolmoPoint at a stride of 2. We select $\tau_{sim}{=}0.8$ by minimally tuning over a few sequences of the EgoTracks training split totaling 12\% of the size of \texttt{Ego50}.

\subsection{Baseline Comparisons}

\begin{table}[t]
    \centering
    \small
    \caption{Comparison with baselines over TREK-150 sequences. }
    \begin{tabular}{lccccc}
    \toprule
    Arm & SS & NPS & P & R & F1 \\
    \midrule
    Molmo+SAM2     & 0.449 & 0.463 & 0.457 & 0.438 & 0.447 \\
    SAM2 & 0.715 & 0.752 & 0.758 & 0.723 & 0.740 \\
    \midrule
    Ours          & \textbf{0.726} & \textbf{0.763} & \textbf{0.762} & \textbf{0.735} & \textbf{0.748} \\
    \bottomrule
    \end{tabular}
    \label{tab:baselines}
\end{table}

We compare our method against two baselines, each at different ends, tracking either with appearance or with text. For the former case, we use SAM2 as it has shown impressive performance on general tracking, analyzing object appearances to inform its predictions. At the other end of the spectrum, we use a combination of MolmoPoint and SAM2 in image mode that we refer to as Molmo+SAM2. These two settings are given initial prompts corresponding to their domain where SAM2 is given the ground truth bounding box at the first frame and Molmo+SAM2 is given the ground truth noun. We convert TREK-150 nouns into human readable nouns by moving the main noun as needed, for example \texttt{pan:dust} becomes "dust pan". 

\paragraph{TREK-150} Looking closely at the 38 sequences where the objects disappear at least once \Cref{fig:trek_absent}, we see that Tracking-by-text improves performance against both baselines across all metrics. Molmo+SAM2's SS is outperformed by 25.6 points and SAM2's SS by 4.2. Our pipeline only acts when SAM2's own signal suggests the object is presumed absent and is not recovered within $n_{trigger}$ frames. On all other cases, Tracking-by-text simply defers to SAM2 for predictions. As such, we remain an improvement of both baselines as seen in \Cref{tab:baselines} where metrics are computed over the entire TREK-150 dataset. Here, Tracking-by-text nets 1.1 points of improvement over SAM2 and 27.7 points over Molmo+SAM2.

\paragraph{EgoTracks} EgoTracks presents longer and more frequent object disappearances giving us an additional insight into how textual memory serves as concise long-term memory. Given the challenging cases presented in \texttt{Ego50}, we see SAM2's memory system fail to relocate objects after long absences. \Cref{fig:full50_bar_chart} shows 6.6 points of improvement over SAM2 in this setting taking SS from 0.475 to 0.542, a \textit{13.8\%} increase in performance. We break down these cases further by disappearance length in \Cref{tab:absence-bins} to isolate our pipeline's effectiveness during long absences. We see that as absence duration increases beyond 10s, Tracking-by-text's tracking success pulls further ahead of SAM2. These findings elucidate textual memory's use as a compact representation of object state. \newline

\noindent We believe that when dealing with egocentric challenges like sudden camera motion and frequent occlusion, trackers designed to follow visually similar features fail as their memory gets filled with absent frames. Text, however, remains invariant near the loss of track as it captures longer present history as memory. As absences grow longer, SAM2's FIFO memory can no longer has reliable information about the last seen state of the object. Our Tracking-by-text pipeline, however, can maintain context on the object's last seen location indefinitely as it does not need to update when the object is not being tracked. The text-only Molmo+SAM2 baseline forgoes memory entirely and therefore severely under-performs. While it can consistently reference \textit{what} the object is should locate is, it cannot reference \textit{where} the object has been leading it to predict on distractors.

\begin{table}[t]
\centering
\small
\setlength{\tabcolsep}{4pt}
\caption{Comparison with the SAM2 baseline on \texttt{Ego50}, split by longest absence duration.}
\begin{tabular}{l cc cc cc}
\toprule
& \multicolumn{2}{c}{$<$10\,s ($n{=}16$)}
& \multicolumn{2}{c}{10--30\,s ($n{=}16$)}
& \multicolumn{2}{c}{30\,s+ ($n{=}18$)} \\
\cmidrule(lr){2-3} \cmidrule(lr){4-5} \cmidrule(lr){6-7}
Metric & SAM2 & Method & SAM2 & Method & SAM2 & Method \\
\midrule
SS  & 0.595 & \textbf{0.612} & 0.424 & \textbf{0.525} & 0.415 & \textbf{0.495} \\
NPS & 0.606 & \textbf{0.625} & 0.429 & \textbf{0.537} & 0.399 & \textbf{0.491} \\
P   & \textbf{0.519} & 0.510 & 0.573 & \textbf{0.680} & \textbf{0.655} & 0.607 \\
R   & 0.595 & \textbf{0.613} & 0.408 & \textbf{0.517} & 0.398 & \textbf{0.485} \\
F1   & 0.554 & \textbf{0.556} & 0.508 & \textbf{0.588} & 0.496 & \textbf{0.540} \\
\bottomrule
\end{tabular}
\label{tab:absence-bins}
\end{table}

\subsection{Pipeline Component Justification}
The design choices behind our pipeline are systematically ablated and summarized in \Cref{tab:ablation}. 

We find that removing the similarity check with DINOv3 reduces SS by 2.1 points largely because MolmoPoint often finds distractor objects, an effect that is in practice mitigated by comparisons with historical appearances. Although SAM2 does this on its own internally, it seems its memory falters in the face of long absences. Our similarity check complements SAM2's version by comparing against features representing across a more comprehensive duration of time.

When removing the SAM2 race, we find SS falls by $2$ points. Without the race condition, MolmoPoint fails to locate objects until they are recognizably within the scene and the similarity check is more likely to pass later when more of the object re-enters the scene. As such, the pipeline without the race finds the object slightly later than it would otherwise reducing recall. However, reserving similar precision suggests that the pipeline recovers roughly the same object SAM2 might have on its own, validating its correctness.

Removing JSON structure prompting does not change performance suggesting that VLMs like PerceptionLM can implement the basic logic of deciding to prefer hand-state in one-shot before returning its response. We maintain the use of JSON structuring as a protection against rare edge cases of faulty output caused when short phrases fail to fit within the max token limit.

\begin{table}
\caption{Ablation results measured over TREK-150. The table is ordered in rank of Success Score (SS) where the bottom row is the best performing setting.}
\centering

\begin{tabular}{lccccc}
\toprule
Setting & SS & NPS & P & R & F1 \\
\midrule
SAM2 baseline   & 0.715 & 0.752 & 0.758 & 0.723 & 0.740  \\
-- DINO         & 0.715 & 0.751 & 0.724 & 0.724 & 0.724  \\
-- SAM2 Race    & 0.706 & 0.741 & \textbf{0.765} & 0.714 & 0.739  \\
-- JSON         & \textbf{0.726} & \textbf{0.763} & 0.762 & \textbf{0.735} & \textbf{0.748}  \\
\midrule
Ours            & \textbf{0.726} & \textbf{0.763} & 0.762 & \textbf{0.735} & \textbf{0.748}  \\
\bottomrule
\end{tabular}

\label{tab:ablation}
\end{table}

\begin{figure*}[t]
  \centering
  \includegraphics[width=\textwidth]{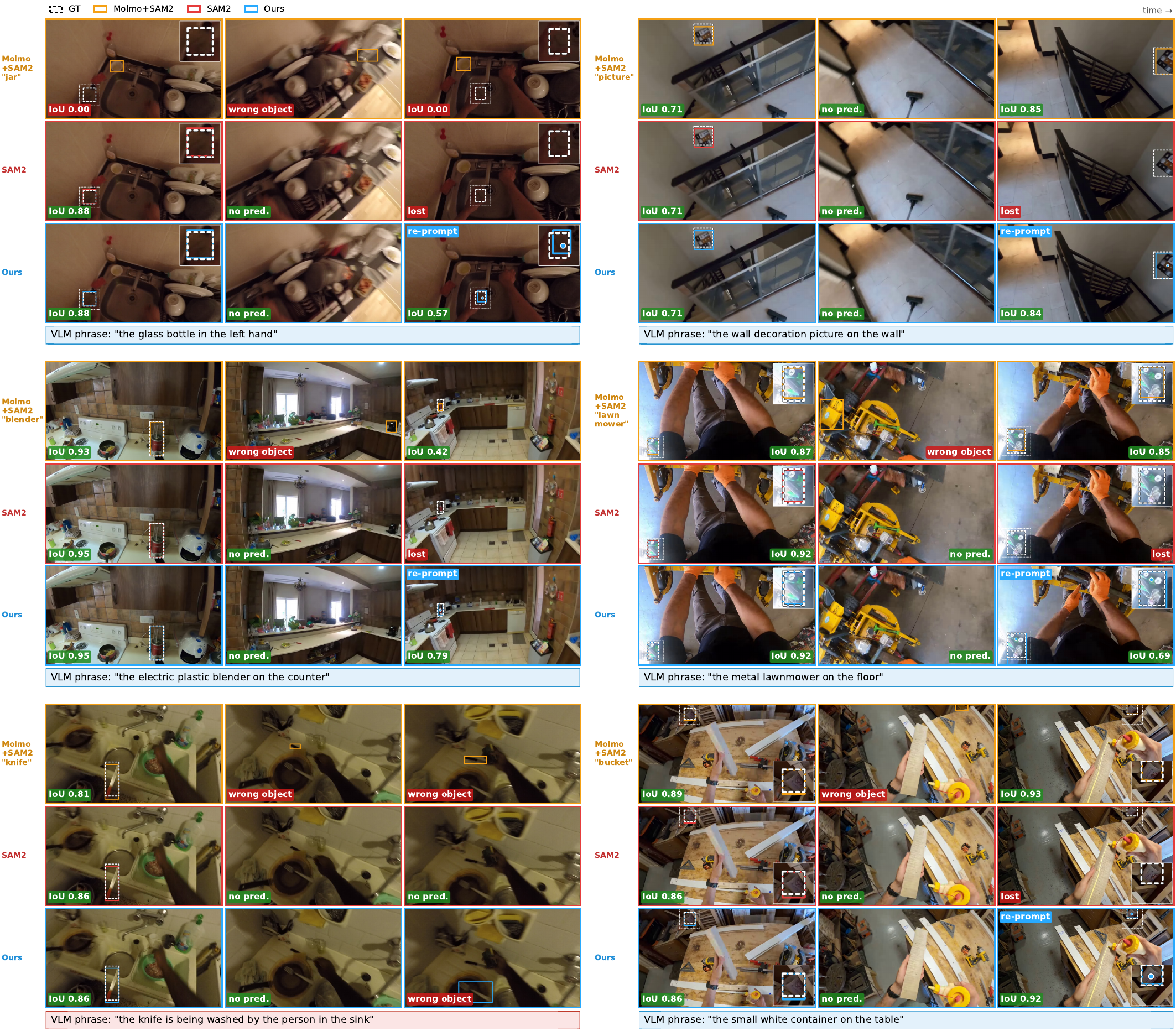}
  \caption{Qualitative examples of tracking. Each group of 3 rows is organized as follows. First row is the naive baseline Molmo+SAM2, followed by SAM2, with our pipeline as the bottom row. The leftmost column of every row is before an object disappearance, the middle column is the frame of disappearance, and the right column is our pipeline finding a match. Molmo+SAM2 is labeled with the noun used and the phrase our pipeline produces is found under its predictions. }
  \label{fig:qual}
\end{figure*}

\subsection{Qualitative Results}
We showcase qualitative tracking results on the two baselines and Tracking-by-text in \Cref{fig:qual}. 
In the 6 different examples, Molmo+SAM2 and SAM2 show a consistent pattern. The former predicts at almost every frame, and is often wrong. SAM2 exhibits the opposite behavior in that it refuses to make predictions after rapid camera motion causes it to lose track. Take, for instance, the sequence in the top left corner. Molmo+SAM2 predicts the wrong object before, during, and after the object's disappearance. SAM2 correctly stops predicting masks while the object is gone after the camera wearer snaps their head to the right but fails to recover the jar even as it re-enters the frame. Tracking-by-text, however, uses its memory to recall that the object was just picked up and is likely to be in the hand upon re-entry, ultimately tracking the jar correctly. This observation holds across examples. Occasionally, Molmo+SAM2 can recover an object simply by looking for the noun at the cost of false positives along the way. We additionally present a failure case of Tracking-by-text wherein semantic similarity is not a strong enough gate the prediction made. Although Tracking-by-text does recover only a few frames later, this example suggests a need for more robust distractor awareness.

\section{Conclusion}
\label{sec:conclusion}

We introduce a simple training-free pipeline, Tracking-by-text, that acts on base trackers to recover from failures. Our system maintains a textual memory of an object's state that assists in re-locating it after a disappearance. We find that by annotating a tracker's history and describing the object's last seen state we can infer where the object may re-enter. This system reliably relocates objects that have been lost by existing trackers, especially in situations of long object disappearances. We compare against a naive baseline testing how pure textual systems fair and against SAM2, a leading appearance-based system, and find that jointly using both appearance based priors and textual memory allow for better performance than when used alone.
\section{LLM Statement}
\label{sec:llm}

The authors of this work take full responsibility for all content and findings. We used generative AI tools for code implementation and execution. These tools were not used for research ideas, experimental design, or evaluation and analysis of the results.
{
    \small
    \bibliographystyle{ieeenat_fullname}
    \bibliography{main}
}

\clearpage
\setcounter{page}{1}
\appendix

\makeatletter
\twocolumn[{%
  \centering
  \Large 
  \textbf{\thetitle} \\
  \vspace{0.5em} Supplementary Material \\
  \vspace{1.0em}
  \begingroup
  \small
  \setlength{\tabcolsep}{4.5pt}
  \def\@captype{table}%
  \caption{Sensitivity of Tracking-by-text to $\tau_{sim}$, computed on the full TREK-150 benchmark and on the 38 sequences in which the target object disappears at least once. Best value per column in \textbf{bold} and the shaded row is our pre-defined operating threshold.}
  \label{tab:sensitivity}
    \begin{tabular}{@{}l ccccc @{\hspace{12pt}} ccccc@{}}
    \toprule
    & \multicolumn{5}{c}{Full TREK-150} & \multicolumn{5}{c}{38 disappearance sequences} \\
    \cmidrule(lr){2-6} \cmidrule(l){7-11}
    Threshold & SS & NPS & P & R & F1 & SS & NPS & P & R & F1 \\
    \midrule
    SAM2 (no gate) & 0.715 & 0.752 & 0.758 & 0.723 & 0.740 & 0.565 & 0.591 & 0.636 & 0.564 & 0.598 \\
    \midrule
    0.60 & 0.720 & 0.758 & 0.735 & 0.730 & 0.732 & 0.559 & 0.581 & 0.558 & 0.559 & 0.559 \\
    0.64 & 0.727 & 0.765 & 0.742 & 0.736 & 0.739 & 0.585 & 0.610 & 0.584 & 0.586 & 0.585 \\
    0.68 & 0.732 & 0.771 & 0.749 & 0.743 & 0.746 & 0.607 & 0.634 & 0.609 & 0.610 & 0.610 \\
    0.72 & \textbf{0.736} & \textbf{0.775} & 0.758 & \textbf{0.746} & \textbf{0.752} & \textbf{0.633} & \textbf{0.664} & 0.649 & \textbf{0.637} & \textbf{0.643} \\
    0.76 & 0.728 & 0.766 & 0.761 & 0.737 & 0.749 & 0.608 & 0.638 & 0.647 & 0.610 & 0.628 \\
    \rowcolor{gray!20}
    \textbf{Ours (0.80)} & 0.726 & 0.763 & \textbf{0.762} & 0.735 & 0.748 & 0.607 & 0.638 & \textbf{0.653} & 0.610 & 0.630 \\
    \bottomrule
    \end{tabular}
    \endgroup
  \vspace{1.5em}
}]
\makeatother

\section{Additional Implementation Details}
\label{app:implementation}

In \cref{alg:pipeline}, we summarize the Track-by-text execution where the reacquisition of a lost object track is part of a greater object tracking loop. Let $\Sv$ be SAM2 initialized for object tracking in video mode and $\Si$ be SAM2 in image mode. Since different model choices can be dropped in as replacements to parts of the system, we leave the functions \texttt{describe}, \texttt{point}, and $\phi$ as generic options for prompting a VLM, querying a grounding model, and mean-pooling features from an encoder. As mentioned in \Cref{sec:experiments}, we leave $\tau_{sim}=0.80$ after tuning on a small subset of training sequences of EgoTracks but $n_{trigger}$ is held at 3 arbitrarily to prevent searching simply when SAM2 has a transitory lapse of judgment.

\begin{figure}[ht!]
    \centering
    \includegraphics{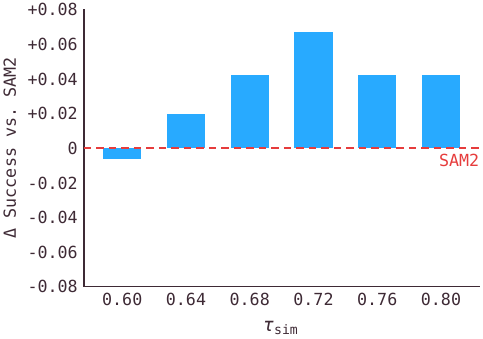}
    \caption{Sensitivity of $\tau_{sim}$ shown as the $\Delta$ Success between (Ours - SAM2). Success score reported over the sequences where Tracking-by-text is triggered across TREK-150 sequences containing at least one disappearance (n=38). Threshold interval computed over [0.6,0.8] with a step size of 0.04.}
    \label{fig:sensitivity}
\end{figure}
\section{Sensitivity Analysis}
\label{app:sensitivity}

To test the robustness of Tracking-by-text, we perform a sensitivity analysis on $\tau_{sim}$ which effectively gates when the pipeline should reprompt SAM2. Over the interval [0.64, 0.8], SS stays above the baseline with little variation as described by \Cref{fig:sensitivity} with only $\tau_{sim}=0.6$ marginally under. The peak is found at $\tau_{sim}=0.72$ but does not widely stray from the general range of SS achieved by other thresholds around it. \Cref{tab:sensitivity} maintains the same pattern across the greater TREK-150 dataset. As expected, the general trend is that a stricter threshold elicits higher precision since it is more conservative on what constitutes a viable re-injection point. As the threshold approaches 1.0, the pipeline is less likely to find matches and will defer to the original SAM2 track, thereby meeting SAM2's performance. As the threshold decreases, however, we can expect performance to more closely resemble that of the -DINO ablation.

\section{Limitations}
\label{app:limits}
We acknowledge key limitations of the Tracking-by-text pipeline. Tracking-by-text triggers only when SAM2 believes an object is missing and recovers false negatives. We assume trackers like SAM2 that may be used in this pipeline are robust when the object is in the scene and are unlikely to produce false positives. By design of the trigger system, the pipeline cannot prevent any incorrect predictions, which if made, will propagate into the pipeline and pollute the future predictions. While models like DAM4SAM \cite{videnovic_distractor-aware_2024} propose techniques to recognize potential distractors that \textit{may} cause false positives so they can be avoided, recognizing when SAM2 is \textit{already} tracking the wrong object remains an open problem.

\begin{algorithm*}[t!]
\caption{Track-by-text pipeline execution order.}\label{alg:pipeline}
\begin{algorithmic}[1]
\Require Frames $F$, initial box $b_0$, threshold $\tau_{sim}$, patience $n_{trigger}$
\Ensure Per-frame bounding boxes \texttt{out}
\Statex
\Function{Reacquire}{$f,\hat{t},\{h_k\}_{k=1}^{3}$}
    \State $(x,y) \gets \texttt{point}(f,\hat{t})$ \Comment{localize in $f$}
    \State $\{m_j\}_{j=1}^{3} \gets \Si(f,(x,y))$ \Comment{candidate masks}
    \State $(k^*,j^*) \gets \arg\max_{k,j}\ \cossim\big(h_k,\phi(m_j)\big)$
    \State \Return $m_{j^*}$ \textbf{if} $\cossim\big(h_{k^*},\phi(m_{j^*})\big) > \tau_{sim}$ \textbf{else} $\varnothing$
\EndFunction
\Statex
\State $\mathcal{H}\gets\varnothing,\ c\gets 0,\ \text{lost}\gets\text{false}$, \text{output} $\gets \varnothing$
\For{$i=1 \text{ to } |F|$}
    \State $(m,s) \gets \Sv(f_i,b_0)$
    \If{\textbf{not} lost}
        \If{$s < 0$}
            \State $c \gets c+1$
            \If{$c=n_{trigger}$}
                \State lost $\gets$ True
                \State $\hat{t} \gets \texttt{describe}(\mathcal{H})$ \Comment{describe target}
                \State $\{h_k\}_{k=1}^{3} \gets \texttt{k-medoids}\big(\{\phi(p)\}_{p\in\mathcal{H}},\,3\big)$ \Comment{get representative features}
            \EndIf
                
        \Else
            \State $c \gets 0$
            \State $\mathcal{H}\gets\mathcal{H}\cup\{\text{bbox}(m)\}$
        \EndIf
    \Else
        \State $\hat{m} \gets \textsc{Reacquire}(f_i,\hat{t}, \{h_k\}_{k=1}^{3})$
        \If{$m = \varnothing$}
            \State $m \gets \hat{m}$

        \EndIf
        \If{$m \neq \varnothing$}
            \State $\mathcal{H}\gets\mathcal{H}\cup\{\Sv(f_i,\bbox(m))\}$
            \State $c\gets 0$
            \State lost $\gets$ False
        \EndIf
    \EndIf
    \State \text{output} $\gets \text{output} \cup \bbox(m)$
\EndFor
\end{algorithmic}
\end{algorithm*}

\section{Visualizations}
\label{app:visualization}
We provide visualizations of the pipeline and qualitative results  \href{https://trackingbytext.github.io/}{here}. This link also provides references to the exact subsets used for benchmarking.

\end{document}